\documentclass[lettersize,journal]{IEEEtran}
\usepackage{amsmath,amsfonts}
\usepackage{algorithmic}
\usepackage{algorithm}
\usepackage{array}
\usepackage[caption=false,font=normalsize,labelfont=sf,textfont=sf]{subfig}
\usepackage{textcomp}
\usepackage{stfloats}
\usepackage{url}
\usepackage{verbatim}
\usepackage{graphicx}
\usepackage[nocompress]{cite} 
\usepackage[colorlinks=true, linkcolor=blue, citecolor=blue, urlcolor=blue]{hyperref} 
\usepackage{booktabs} 
\usepackage{amsfonts}
\usepackage{amsmath} 
\usepackage{multirow}
\usepackage{makecell}
\usepackage{tabularx}

\usepackage[table]{xcolor}
\definecolor{lightyellow}{RGB}{255,249,204}
\definecolor{darkyellow}{RGB}{255,215,140}

\begin{document}

\title{High-Resolution Image Harmonization via Adaptive-Interval Color Parameterization}

\author{Quanling Meng, Qinglin Liu, Zonglin Li, Xiangyuan Lan, Shengping Zhang, Liqiang Nie
\thanks{Quanling Meng, Qinglin Liu, Zonglin Li, Shengping Zhang and Liqiang Nie are with the School of Computer Science and Technology, Harbin Institute of Technology, China (e-mail: quanling.meng@hit.edu.cn; qinglin.liu@outlook.com; zonglin.li@hit.edu.cn; s.zhang@hit.edu.cn; nieliqiang@gmail.com).}
\thanks{Xiangyuan Lan is with Peng Cheng Laboratory, China (e-mail: lanxy@pcl.ac.cn).}
\thanks{Corresponding author: Shengping Zhang (s.zhang@hit.edu.cn).}
}



\maketitle

\begin{abstract}
Image harmonization aims to adjust the foreground appearance to seamlessly blend with the background, serving as a crucial step in image composition.
To avoid the prohibitive computational cost of full-resolution pixel-wise inference,
existing high-resolution image harmonization methods typically 
predict transformation parameters at low resolution and apply them via either global color adjustments or spatially upsampled parameter maps.
However, these strategies either lack the capacity to capture local color variations or rely on lossy spatial interpolation of parameter maps, failing to capture local color non-linearities at high resolution.
To address this problem, we propose Adaptive-Interval Color Parameterization (AICP), a framework that predicts pixel-wise affine transformation coefficients and adaptively adjusts color-axis sampling intervals to model local color non-linearities at high resolution.
First, at low resolution, a parameter network generates position-dependent three-dimensional lookup tables (3D LUTs) that map the channel color value and pixel spatial coordinates to the corresponding affine coefficients.
Second, the network further predicts position-dependent sampling intervals to construct per-channel adaptive-interval 3D LUTs, enabling the representational capacity to be adaptively allocated based on local color distributions.
Finally, a customized CUDA kernel queries the per-channel LUTs using the color value and spatial coordinates of each pixel to obtain per-pixel affine coefficients, which are applied to produce the harmonized output with high computational efficiency.
Extensive experiments demonstrate that the proposed method achieves state-of-the-art performance with a compact architecture and an improved accuracy-efficiency trade-off.
The code is available at \url{https://github.com/lingtianxia123/AICP}.
\end{abstract}


\section{Introduction}
\IEEEPARstart{I}{mage} composition~\cite{chen2019toward,azadi2020compositional,niu2021making,zhang2023interactive} 
aims to adjust the foreground appearance to seamlessly blend with the background, supporting broad applications in digital art, entertainment, e-commerce~\cite{chen2019toward, weng2020misc, zhang2020and}, and data augmentation~\cite{dwibedi2017cut, remez2018learning, ouyang2018pedestrian}.
However, since the foreground and background may be captured under disparate illumination and camera conditions, directly pasting the foreground onto the background usually introduces noticeable appearance discrepancies.
Image harmonization bridges this appearance gap by adjusting
the foreground color to seamlessly integrate with the background, which is a crucial step in image editing.

\begin{figure}[!t]
\centering
\includegraphics[width=1.0\linewidth]{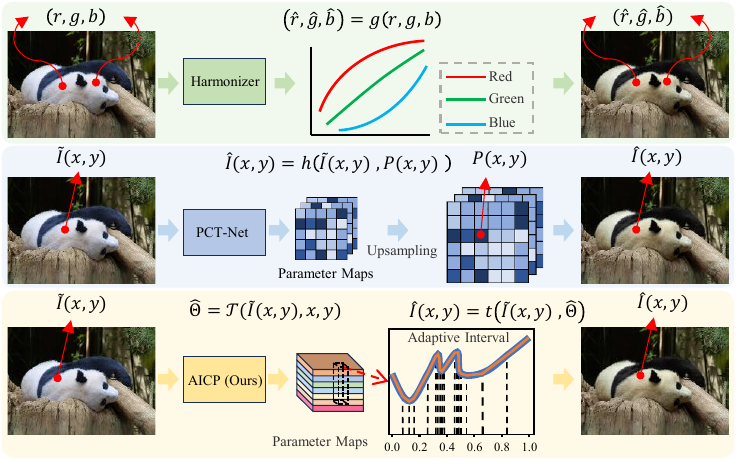}
\caption{
Comparison of different high-resolution image harmonization methods.
Global color adjustment methods (e.g., Harmonizer~\cite{ke2022harmonizer}) perform image-level RGB-to-RGB transformations based solely on color values.
Methods based on spatially upsampled parameter maps (e.g., PCT-Net~\cite{guerreiro2023pct}) derive per-pixel transformations solely from spatial positions.
In contrast, the proposed AICP queries per-channel adaptive-interval 3D LUTs using both the color value and spatial coordinates of each pixel, enabling color-adaptive transformations that vary with pixel colors rather than spatial position alone.
}
\label{fig-example}
\end{figure}

Traditional image harmonization methods~\cite{cohen2006color,jia2006drag,perez2023poisson,pitie2005n,reinhard2001color,sunkavalli2010multi,tao2013error} primarily match foreground and background color statistics using handcrafted features.
Because they neglect scene semantics, such approaches often yield suboptimal results when the foreground and background exhibit substantial appearance discrepancies.
Deep learning-based methods~\cite{tsai2017deep,hao2020image,cun2020improving,cong2020dovenet,ling2021region,guo2021intrinsic,sofiiuk2021foreground,cong2021bargainnet,xing2022composite,guo2023transformer} have subsequently become the dominant paradigm and substantially advanced harmonization quality.
Most of these approaches employ encoder-decoder networks to directly regress harmonized RGB images at low resolution (e.g., $256 \times 256$ pixels), whereas practical photography and graphic design workflows routinely require high-resolution outputs.
Although such dense pixel-to-pixel models can theoretically process images of arbitrary size, their computational and memory costs become prohibitive at multi-megapixel resolutions.

Several recent methods~\cite{ke2022harmonizer,liang2022spatial,xue2022dccf,guerreiro2023pct} specifically address high-resolution image harmonization.
To reduce computational costs, they predict transformation parameters from a low-resolution composite image and apply them to the corresponding high-resolution image, rather than generating the final result directly at full resolution.
As illustrated in Fig.~\ref{fig-example}, existing approaches fall broadly into two categories.
First, Harmonizer~\cite{ke2022harmonizer} and S$^{2}$CRNet~\cite{liang2022spatial} predict image-level parameters for global RGB-to-RGB adjustments. 
Because these adjustments depend solely on pixel color and disregard spatial context, pixels sharing the same color receive identical modifications regardless of their location.
Second, PCT-Net~\cite{guerreiro2023pct} and DCCF~\cite{xue2022dccf} predict low-resolution parameter maps and spatially upsample them to obtain per-pixel transformation parameters determined solely by spatial coordinates.
Yet spatial upsampling introduces interpolation errors across fine structures and cannot model color-dependent non-linearities at high resolution.
Thus, neither paradigm jointly conditions the color transformation on both pixel color and spatial position, often yielding visually inconsistent composites.

\begin{figure}[!t]
\centering
\includegraphics[width=1.0\linewidth]{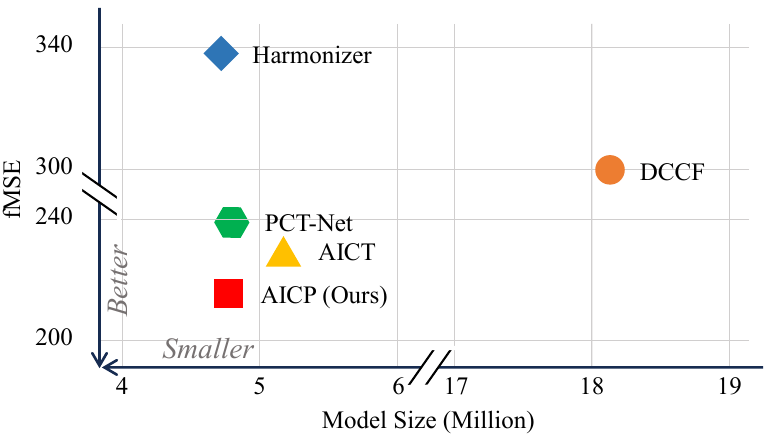}
\caption{
Comparison of model size and performance (fMSE) on the full-resolution images (with resolutions up to $6048\times4032$) of the iHarmony4 dataset~\cite{cong2020dovenet}.
The proposed AICP achieves state-of-the-art performance with a model size comparable to existing methods.
}
\label{fig-model-size}
\end{figure}

To address these limitations, we propose Adaptive-Interval Color Parameterization (AICP), a substantially improved framework over AICT~\cite{meng2024high} for high-resolution image harmonization.
AICP predicts and interpolates transformation coefficients in parameter space, which contains less high-frequency content and thus incurs fewer interpolation errors than direct interpolation in image space~\cite{guerreiro2023pct}.
As illustrated in Fig.~\ref{fig-example}, rather than relying on global color adjustments or spatially upsampled parameter maps, AICP queries per-channel adaptive-interval three-dimensional lookup tables (3D LUTs) using each pixel's channel intensity and spatial coordinates, enabling transformations that adapt jointly to local color and spatial position.
First, a parameter network generates position-dependent 3D LUTs for each color channel, mapping both spatial coordinates and channel values to affine transformation coefficients across diverse local contexts.
Second, the network predicts position-dependent sampling intervals along each color axis to dynamically allocate representational capacity according to local color distributions, improving local non-linear modeling without requiring cascaded LUTs~\cite{meng2024high}.
Third, a custom CUDA kernel performs lookup and trilinear interpolation in a single differentiable pass, enabling end-to-end training and fast full-resolution inference with low memory overhead.
As shown in Fig.~\ref{fig-model-size}, AICP achieves state-of-the-art foreground Mean Squared Error (fMSE) on the full-resolution images of the iHarmony4 dataset~\cite{cong2020dovenet}, while maintaining a model size comparable to those of Harmonizer~\cite{ke2022harmonizer} and PCT-Net~\cite{guerreiro2023pct}.
The main contributions of this work are summarized as follows:

\begin{itemize}

    \item We propose Adaptive-Interval Color Parameterization (AICP) for high-resolution image harmonization, performing color- and position-adaptive pixel-wise transformations in a continuous parameter space.
    
    \item We design per-channel adaptive-interval 3D LUTs with position-dependent sampling intervals that allocate representational capacity according to local color distributions while capturing cross-channel interactions.

    \item Extensive experiments demonstrate that AICP achieves state-of-the-art performance on both high- and low-resolution benchmarks while maintaining a compact architecture and an improved accuracy-efficiency trade-off.

\end{itemize}

This work substantially extends our preliminary conference version~\cite{meng2024high}.
First, instead of regressing color values at LUT knots, we predict per-pixel affine coefficients in a continuous parameter space, enabling more accurate modeling of local color non-linearities.
Second, we replace the cascaded LUT design with a direct interval prediction mechanism, eliminating redundant transformations and simplifying the architecture.
Third, we develop a customized CUDA kernel for efficient lookup and interpolation, enabling practical end-to-end training.
Fourth, we provide broader benchmarks, in-depth efficiency analyses, hyper-parameter studies, and real-world user studies.
Experimental results show that AICP achieves consistent and significant improvements over AICT in both accuracy and accuracy-efficiency trade-off.

\section{Related Work}

\subsection{Image Harmonization}

Existing image harmonization methods can be broadly divided into low-resolution and high-resolution approaches.
Low-resolution methods~\cite{cong2020dovenet,cun2020improving,sofiiuk2021foreground,ling2021region} typically train encoder-decoder networks to generate the harmonized image at a fixed low resolution (e.g., $256 \times 256$). 
While these methods are computationally efficient, they cannot produce high-resolution outputs directly.

To reduce computational costs, recent high-resolution image harmonization methods~\cite{ke2022harmonizer,liang2022spatial,xue2022dccf,guerreiro2023pct,cong2022high,wang2023semi} typically take a low-resolution image as input to predict transformation parameters, which are subsequently applied to the high-resolution image.
These methods can be roughly categorized into two groups.
The first group, including Harmonizer~\cite{ke2022harmonizer}, S$^{2}$CRNet~\cite{liang2022spatial}, and Wang et al.~\cite{wang2023semi}, predicts image-level parameters for global color adjustments.
For instance, Harmonizer regresses parameters for a series of white-box filters, whereas S$^{2}$CRNet predicts parameters for piece-wise curves.
However, since these image-level parameters are applied globally, pixels with the same color value receive identical transformations regardless of their spatial locations.

The second group, such as DCCF~\cite{xue2022dccf} and PCT-Net~\cite{guerreiro2023pct}, predicts low-resolution parameter maps and upsamples them for pixel-wise transformations.
While DCCF acquires neural filter maps, PCT-Net predicts affine transformation parameter maps.
A hybrid approach, CDTNet~\cite{cong2022high}, performs low-resolution pixel-to-pixel transformation and high-resolution color-to-color transformation in parallel.
Although these methods incorporate spatial variations, the upsampled parameters depend solely on spatial positions, and the spatial interpolation can introduce errors, making it difficult to model color-dependent non-linearities accurately.

In summary, existing high-resolution methods either ignore spatial context or rely on lossy spatial upsampling. 
To address these limitations, AICP predicts position-dependent affine coefficients and adaptive sampling intervals. 
By querying the per-channel 3D LUTs with both color values and spatial coordinates, AICP captures local color non-linearities without relying on spatial upsampling.

\begin{figure*}[!t]
\centering
\includegraphics[width=\linewidth]{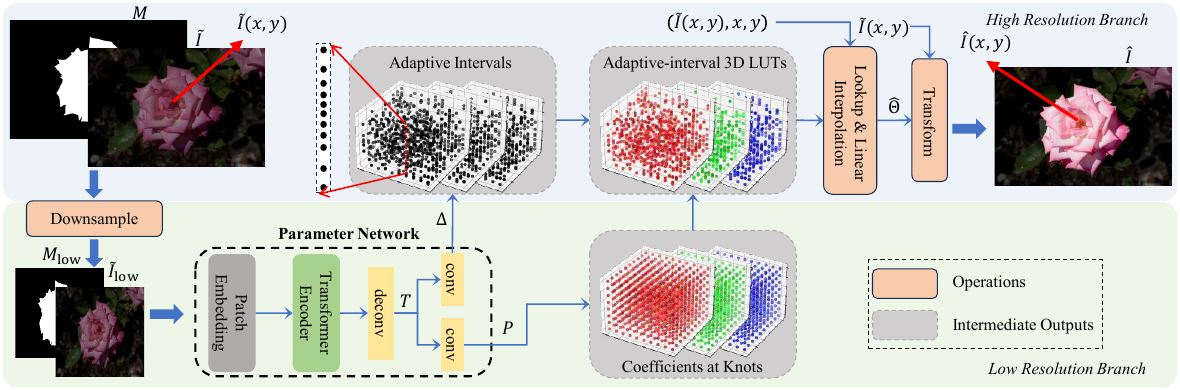}
\caption{
Overview of the proposed AICP framework. AICP comprises a high-resolution (HR) branch and a low-resolution (LR) branch.
In the LR branch, the composite image $\tilde{I}$ and foreground mask $M$ are downsampled and fed into the Parameter Network, which predicts affine coefficients at the knot points together with adaptive sampling intervals to construct per-channel adaptive-interval 3D LUTs.
In the HR branch, these LUTs are queried using the color value and spatial coordinates of each pixel to yield per-pixel affine coefficients $\hat{\Theta}$, which are then applied to the input colors to produce the harmonized image $\hat{I}$.
}
\label{fig-model}
\end{figure*}

\subsection{LUT-based Image Enhancement}

Lookup tables (LUTs) approximate multivariate color mappings via fast table indexing and interpolation, making them well-suited for real-time image processing.
Early learning-based methods typically predict image-dependent weights to fuse a set of learnable basis 3D LUTs for global RGB-to-RGB transformations.
For example, Zeng et al.~\cite{zeng2020learning} learn multiple basis 3D LUTs and predict content-dependent weights to fuse them, while Wang et al.~\cite{wang2021real} introduce a two-head weight predictor for image-level adaptation and pixel-wise category fusion.

To further enhance the expressiveness of LUTs, several works focus on optimizing the sampling strategy and structural design. 
Yang et al.~\cite{yang2022adaint} propose AdaInt to achieve flexible sampling point allocation by learning non-uniform intervals in the 3D color space.
Subsequently, they introduce SepLUT~\cite{yang2022seplut}, which decomposes a single color transform into a cascade of sub-transforms to increase cell utilization within the LUT.
In addition, Zhang et al.~\cite{zhang2023adaptively} employ hash techniques to reduce spatial complexity, and Liu et al.~\cite{liu20234d} learn context-aware 4D LUTs for pixel-level adjustments.

While these methods have achieved remarkable success in image enhancement, they either perform global transformations or rely on expanded dimensions (e.g., 4D LUTs) to introduce spatial contexts, without a unified color-and-space joint query mechanism.
In contrast, our AICP extends the idea of adaptive intervals to per-channel position-dependent 3D LUTs. 
By directly predicting non-uniform sampling intervals and querying the LUTs with both color values and spatial coordinates, AICP achieves pixel-wise color transformations without relying on cascaded LUTs or lossy spatial upsampling.

\section{Method}

\subsection{Overview}

Given a composite image $\tilde{I} \in \mathbb{R}^{H \times W \times 3}$ and a binary foreground mask $M \in \{0, 1\}^{H \times W}$, image harmonization aims to adjust the foreground appearance to produce a harmonized image $\hat{I} \in \mathbb{R}^{H \times W \times 3}$ close to the ground-truth image $I \in \mathbb{R}^{H \times W \times 3}$.
To achieve high-resolution image harmonization at a low computational cost, we propose an Adaptive-Interval Color Parameterization (AICP) method, which formulates the task as a pixel-wise affine coefficient prediction problem.
Unlike methods that spatially upsample low-resolution parameter maps, AICP queries per-channel adaptive-interval 3D LUTs using both the channel intensity and spatial coordinates of each pixel, enabling transformations that adapt jointly to color and position.
As shown in Fig.~\ref{fig-model}, AICP consists of a high-resolution (HR) branch and a low-resolution (LR) branch.
In the LR branch, $\tilde{I}$ and $M$ are first downsampled to obtain a low-resolution composite image $\tilde{I}_{\text{low}} \in \mathbb{R}^{H' \times W' \times 3}$ and foreground mask $M_{\text{low}} \in \{0, 1\}^{H' \times W'}$, where $H' < H$ and $W' < W$.
They are then fed into a parameter network to predict, for each color channel, a set of adaptive sampling intervals and affine transformation coefficients, which form a position-dependent 3D LUT for that channel.
In the HR branch, the three per-channel LUTs are queried for each pixel to produce per-pixel affine coefficients, which are then applied to perform the color transformation on the RGB values.
The predicted sampling intervals allow each LUT to adaptively allocate its representational capacity based on local color distributions, thereby modeling local non-linearities of the color transformation at high resolution.
A custom CUDA kernel performs lookup and trilinear interpolation within the per-channel 3D LUTs in a single pass, enabling end-to-end training and efficient inference on high-resolution images.

\subsection{Per-Pixel Parameter Prediction}\label{sec:param}

As illustrated in Fig.~\ref{fig-model}, AICP adopts a Parameter Network to predict affine coefficients from the low-resolution input.
The composite image $\tilde{I}_{\text{low}}$ and foreground mask $M_{\text{low}}$ are concatenated along the channel dimension and fed into the network.
The network consists of a Transformer encoder~\cite{guo2023transformer} and a lightweight decoder.
The encoder divides the input into non-overlapping patches, projects each patch into an embedding space, and processes the resulting patch embeddings through a sequence of Transformer layers to capture global contextual information.
The decoder then applies a transposed convolution to the encoded features to produce a latent feature map $T \in \mathbb{R}^{H' \times W' \times C}$ at low resolution.

To obtain the affine coefficients, a $1 \times 1$ convolution is applied to $T$, producing a parameter map $P \in \mathbb{R}^{H' \times W' \times 12N}$, where $N$ denotes the number of knots along each color axis.
The $12N$ channels are organized as $4$ affine coefficients for each of the $3$ color channels at each of the $N$ knots.
Formally, we split $P$ into three per-channel LUTs $L_i \in \mathbb{R}^{H' \times W' \times N \times 4}$ for $i \in \{R, G, B\}$.
Each $L_i$ forms a position-dependent 3D LUT spanning spatial height, spatial width, and the intensity axis of channel $i$, with each grid entry storing a four-dimensional affine coefficient vector.
Along the color axis, $L_i$ holds $N$ adaptive-interval knots, each storing four affine coefficients.
For each pixel, querying $L_i$ at its spatial position and its value of channel $i$~\cite{song2022multi} yields four per-pixel coefficients $\{a_{i1}, a_{i2}, a_{i3}, b_i\}$, which determine the contribution of all three input channels to output channel $i$.
The coefficients retrieved from the three LUTs are then assembled into the full $3 \times 3$ affine matrix $A$ and bias vector $\mathbf{b}$.

Unlike AICT~\cite{meng2024high}, which stores and interpolates output color values at LUT knots, AICP predicts and interpolates affine transformation coefficients at each knot.
This design offers two key advantages.
First, interpolating transformation coefficients introduces fewer interpolation errors than interpolating color values, as the parameter space contains less high-frequency content~\cite{xue2022dccf,guerreiro2023pct}.
This enables AICP to model local color transformations more accurately at high resolution.
Second, the affine formulation captures cross-channel dependencies, as each output channel is formed as a linear combination of all three input channels plus a bias rather than being transformed independently.

Specifically, for a pixel at coordinate $(x, y)$ with color values $(R, G, B)$, the harmonized color values $(\hat{R}, \hat{G}, \hat{B})$ are computed as
\begin{equation}
\begin{bmatrix} \hat{R} \\ \hat{G} \\ \hat{B} \end{bmatrix} =
\begin{bmatrix} a_{11} & a_{12} & a_{13} \\ a_{21} & a_{22} & a_{23} \\ a_{31} & a_{32} & a_{33} \end{bmatrix}
\begin{bmatrix} R \\ G \\ B \end{bmatrix} +
\begin{bmatrix} b_1 \\ b_2 \\ b_3 \end{bmatrix}
\end{equation}
where $A = [a_{ij}] \in \mathbb{R}^{3 \times 3}$ is the affine matrix and $\mathbf{b} = [b_i] \in \mathbb{R}^{3}$ is the bias vector.
Equivalently, the queried coefficients can be organized by output channel as $\hat{\Theta} = \{\hat{\Theta}_R, \hat{\Theta}_G, \hat{\Theta}_B\}$, where $\hat{\Theta}_i = \{a_{i1}, a_{i2}, a_{i3}, b_i\}$ for $i \in \{R, G, B\}$.
Note that the input color values serve as both the query indices to obtain the coefficients from the LUTs and the actual values to be transformed.
By predicting affine coefficients, AICP models a wider range of color transformations, which is further enhanced by the adaptive interval learning described in Section~\ref{sec:interval}.

\subsection{Adaptive Interval Learning}\label{sec:interval}

Recall that the per-channel LUTs $L_i$ defined in Section~\ref{sec:param} contain the affine coefficients at $N$ knot points along each color axis at every spatial location.
The positions of these knots determine how the representational capacity of the LUT is distributed across the color space.
Uniform sampling, as used in most existing LUT-based methods~\cite{zeng2020learning,wang2021real}, allocates equal capacity to all color ranges.
However, the color distribution of a natural image is highly non-uniform, and the complexity of color transformations varies significantly across different regions.
To address this, AICP predicts spatially varying sampling intervals to allocate knots adaptively according to local image content and color distributions.
Specifically, a $1 \times 1$ convolution is applied to the latent feature $T$, producing an interval map $\Delta \in \mathbb{R}^{H' \times W' \times 3 \times (N-1)}$, where $N-1$ denotes the number of intervals between the $N$ knots of each of the three color channels.
These intervals are normalized via a softmax operation along the last dimension
\begin{equation}
\tilde{\Delta} = \operatorname{Softmax}(\Delta)
\end{equation}
ensuring that each interval lies in $[0, 1]$ and that the intervals sum to one along the last dimension.
Subsequently, the knot positions are obtained by cumulative summation of $\tilde{\Delta}$ along the same dimension, followed by concatenation with a zero
\begin{equation}
V = [0; \operatorname{Cumsum}(\tilde{\Delta})]
\end{equation}
where $V \in \mathbb{R}^{H' \times W' \times 3 \times N}$ denotes the resulting knot positions, with $N$ knots per color channel.
We denote the color channel slice of $V$ for the color channel
$i \in \{R, G, B\}$ as $V_i \in \mathbb{R}^{H' \times W' \times N}$.
Prepending zero anchors the first knot at $0$, while the cumulative sum of softmax-normalized intervals places the final knot at $1$ by construction, ensuring that the LUT spans the full normalized intensity range $[0, 1]$.

Unlike AICT~\cite{meng2024high}, which approximates non-uniform sampling by cascading two LUTs, AICP directly predicts the sampling intervals.
This design eliminates the need for cascaded transformations, simplifies the network architecture, and allows the intervals to be learned end-to-end in a single stage.
Since the intervals are predicted at each spatial location of the low-resolution feature map, the resulting LUTs are position-dependent, enabling spatially varying allocation of representational capacity across the image.

\subsection{Efficient CUDA-based LUT Query}\label{sec:cuda}

Given the per-channel adaptive-interval 3D LUTs, the HR branch utilizes them to process the full-resolution composite image.
For each color channel $i \in \{R, G, B\}$ of each pixel, the query is performed using a three-dimensional coordinate $(x, y, c_i) \in [0,1]^3$, where $(x, y)$ are the normalized spatial coordinates and $c_i$ is the normalized color value of the same channel.
Without loss of generality, the lookup and interpolation are described for a single channel, and the same procedure is applied independently to the R, G, and B channels.
The queried coefficients of channel $i$ are denoted as $\hat{\Theta}_i = \{a_{i1}, a_{i2}, a_{i3}, b_i\} \in \mathbb{R}^4$, where $a_{i1}, a_{i2}, a_{i3}$ form the $i$-th row of the affine matrix $A$, and $b_i$ is the corresponding bias.
Within the per-channel adaptive-interval 3D LUTs, lookup and interpolation operations are performed to produce the per-pixel affine coefficients of channel $i$.
These coefficients together define the affine color transformation
\begin{equation}
\hat{\Theta}_i = \mathcal{T}(x, y, c_i; \, L_i, V_i)
\end{equation}
where $\mathcal{T}(\cdot)$ denotes the LUT lookup and interpolation operation, $L_i$ denotes the LUT parameter values, and $V_i \in \mathbb{R}^{H' \times W' \times N}$ denotes the corresponding per-location knot positions.
In contrast to existing LUT-based transforms that share a single set of sampling coordinates across the entire image,
AICP predicts a distinct set of knot positions at every spatial location, 
so that the same color value may fall into different intervals at different positions.
This function is differentiable with respect to $L_i$ and $V_i$, enabling end-to-end training of the entire framework.

\begin{figure}[!t]
\centering
\includegraphics[width=\linewidth]{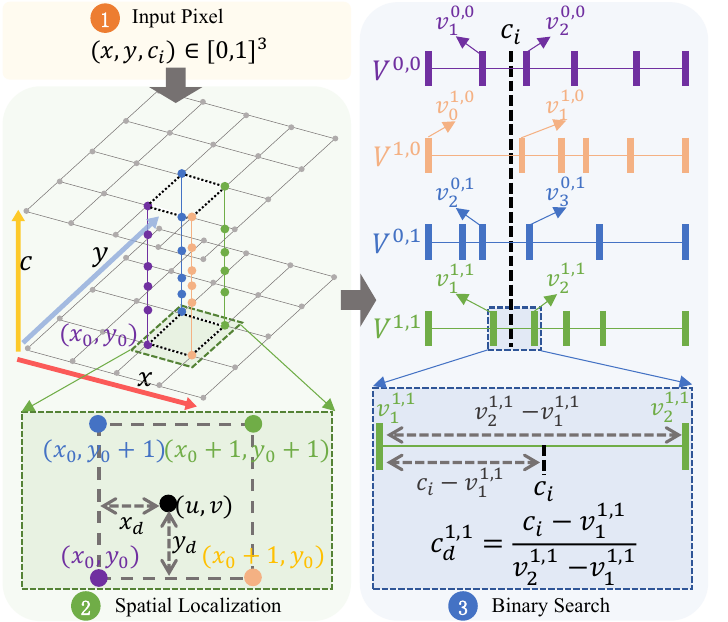}
\caption{
Illustration of the lookup process for a single channel $i$.
Given an input pixel $(x, y, c_i) \in [0,1]^3$, the normalized spatial coordinates $(x, y)$ are mapped to the continuous grid position $(u, v)$ to locate the four surrounding grid points, which are indexed by $(p, q) \in \{0,1\}^2$ relative to the bottom-left point $(x_0, y_0)$, with fractional offsets $(x_d, y_d)$.
At each grid point $(p, q)$, a binary search over its own knot sequence $V^{p,q}$ identifies the interval $k^{p,q}$ that contains $c_i$, yielding the color offset $c_d^{p,q}$.
Since the knot positions vary across spatial locations, the same color value may fall into different intervals at different grid points.
The two endpoints of each interval provide the eight coefficient vectors used by the subsequent interpolation.
}
\label{fig-lookup}
\end{figure}

\textbf{Lookup.}
As illustrated in Fig.~\ref{fig-lookup}, the lookup proceeds in two stages.
First, the spatial coordinates $(x, y)$ locate the four surrounding grid points in the LUT grid.
Since the spatial grid is uniform, the grid position of $(x, y)$ is computed as
\begin{equation}
u = x \cdot (W' - 1), \quad v = y \cdot (H' - 1)
\end{equation}
and the grid indices and fractional offsets of the four points are computed as
\begin{equation}
\begin{split}
x_0 = \min(\lfloor u \rfloor, W'-2), \quad & y_0 = \min(\lfloor v \rfloor, H'-2), \\
x_d = u - x_0, \quad & y_d = v - y_0
\end{split}
\end{equation}
where $(x_0, y_0)$ is the index of the bottom-left grid point and $(x_d, y_d) \in [0, 1)^2$ are the fractional offsets within the cell.
The $\min(\cdot, \cdot)$ operation keeps the indices within the valid ranges $[0, W'-2]$ and $[0, H'-2]$.
The knot positions and the coefficient vectors at these four grid points are slices of the full tensors $V_i$ and $L_i$.
Specifically, let $V^{p,q} = V_i[\,y_0 + q,\, x_0 + p,\, :\,] \in \mathbb{R}^{N}$ denote the knot sequence at grid point $(p,q) \in \{0,1\}^2$, and $L^{p,q} = L_i[\,y_0 + q,\, x_0 + p,\, :\,,\, :\,] \in \mathbb{R}^{N \times 4}$ denote the corresponding coefficients, whose $k$-th row $L^{p,q}_k \in \mathbb{R}^{4}$ stores the 4 affine coefficients at the $k$-th knot.
Second, at each grid point $(p, q)$, a binary search over $V^{p,q} = [v_0^{p,q}, \dots, v_{N-1}^{p,q}]$ identifies the color interval that contains $c_i$.
Formally, for a grid point $(p, q)$ with $v_0^{p,q} = 0$ and $v_{N-1}^{p,q} = 1$, the binary search returns the interval index $k^{p,q}$ such that
\begin{equation}
v_{k^{p,q}}^{p,q} \leq c_i < v_{k^{p,q}+1}^{p,q}, \quad k^{p,q} \in \{0, 1, \dots, N-2\}
\end{equation}
and the color offset within this interval is computed as
\begin{equation}
c_d^{p,q} = \frac{c_i - v_{k^{p,q}}^{p,q}}{v_{k^{p,q}+1}^{p,q} - v_{k^{p,q}}^{p,q}}
\end{equation}
Because the knot positions $V^{p,q}$ vary across spatial locations, the binary search must be performed separately at each of the four surrounding grid points, and these points may return different interval indices for the same $c_i$.

\textbf{Interpolation.}
Each of the four spatial grid points contributes the two endpoints of its identified color interval, forming a total of eight coefficient vectors $\{L^{p,q}_{k^{p,q}+j}\}$ indexed by $(p,q,j) \in \{0,1\}^3$.
Here, $L^{p,q}_{k^{p,q}+j} \in \mathbb{R}^{4}$ denotes the coefficient vector stored at corner $(x_0 + p,\, y_0 + q)$, where $j \in \{0, 1\}$ indicates the left ($j=0$) or right ($j=1$) endpoint of the identified interval.
After querying these eight vectors, we perform a trilinear interpolation over this $2 \times 2 \times 2$ neighborhood to compute the per-pixel affine coefficients
\begin{equation}
\hat{\Theta}_i = \sum_{p,q,j \in \{0,1\}} w_{p,q,j} \, L^{p,q}_{k^{p,q}+j}
\end{equation}
where the interpolation weights are given by
\begin{equation}
\begin{split}
w_{p,q,j} = \, & (1-x_d)^{1-p} x_d^{p} \,(1-y_d)^{1-q} y_d^{q} \times \\
            & (1-c_d^{p,q})^{1-j} (c_d^{p,q})^{j}
\end{split}
\end{equation}
Here, $c_d^{p,q}$ denotes the color offset at the spatial grid point $(p,q)$, which may differ across the four points because each point has its own knot sequence.
Because all weights are non-negative and sum to one, $\hat{\Theta}_i$ forms a convex combination of the eight corner vectors, ensuring bounded and smooth coefficient interpolation across cell boundaries.
Since adjacent cells share grid points and adjacent intervals share a knot, the queried coefficients vary continuously with both $(x, y)$ and $c_i$.

\textbf{Backpropagation.}
Gradients are required with respect to the LUT values $L_i$ and the knot positions $V_i$, as these are the only lookup inputs that depend on the learnable parameters.
Recall that $L^{p,q}_{m+j}$ denotes the coefficient vector stored at the spatial grid point $(p,q)$ and the $j$-th endpoint of the interval selected there, with $m = k^{p,q}$, and that $v_m^{p,q}$ and $v_{m+1}^{p,q}$ are the two knots of that interval.
Since the interval index $k^{p,q}$ is piecewise constant in $c_i$ and in the knot positions, its derivatives vanish almost everywhere and are omitted.
The gradient with respect to the LUT values follows directly from the interpolation weights
\begin{equation}
\frac{\partial \hat{\Theta}_i}{\partial L^{p,q}_{m+j}} = w_{p,q,j}
\label{eq:grad_L}
\end{equation}
For the knot positions, moving either endpoint changes the color offset and hence the two interpolation weights.
Substituting $\partial c_d^{p,q}/\partial v_m^{p,q}=-(1-c_d^{p,q})/g^{p,q}$, $\partial c_d^{p,q}/\partial v_{m+1}^{p,q}=-c_d^{p,q}/g^{p,q}$, and $\partial w_{p,q,j}/\partial c_d^{p,q}=(2j-1)\omega^{p,q}$ into the chain rule yields
\begin{align}
\frac{\partial \hat{\Theta}_i}{\partial v_m^{p,q}}
&= -\frac{1-c_d^{p,q}}{g^{p,q}}\,\omega^{p,q}\big(L^{p,q}_{m+1}-L^{p,q}_{m}\big)
\label{eq:grad_v_m}\\
\frac{\partial \hat{\Theta}_i}{\partial v_{m+1}^{p,q}}
&= -\frac{c_d^{p,q}}{g^{p,q}}\,\omega^{p,q}\big(L^{p,q}_{m+1}-L^{p,q}_{m}\big)
\label{eq:grad_v_mp1}
\end{align}
where $g^{p,q}=v_{m+1}^{p,q}-v_m^{p,q}$ and $\omega^{p,q}=(1-x_d)^{1-p}x_d^{p}(1-y_d)^{1-q}y_d^{q}$ is the spatial weight.
Since $V_i$ is not a free parameter but is obtained from the interval map $\Delta_i$ through the softmax normalization and the cumulative summation, these gradients are further propagated to $\Delta$ by automatic differentiation, so that the sampling intervals are learned end-to-end.

\textbf{CUDA Implementation.}
This operation cannot be efficiently implemented with standard tensor operators for two reasons.
First, the sampling intervals are non-uniform and position-dependent, so the mapping from a color value to its neighboring knots is data-dependent and cannot be expressed as a fixed-grid interpolation.
Second, end-to-end training requires backpropagating gradients through the per-pixel binary search to the spatially varying knot positions $V$, which is not supported by standard fixed-grid interpolation operators without materializing prohibitive intermediate tensors.
To address these issues, we implement a customized CUDA kernel that performs the lookup, the binary search, and the trilinear interpolation in a single pass.
A corresponding backward kernel computes the gradients in
Eqs.~\eqref{eq:grad_L}--\eqref{eq:grad_v_mp1}, enabling end-to-end training of the entire framework.
Compared with implementing adaptive intervals via cascaded 3D LUTs under the same affine parameterization, this kernel performs the lookup directly on the adaptive-interval LUTs, reducing runtime and memory overhead while making AICP highly practical for real-world high-resolution images.

\textbf{Output Generation.}
The queried affine coefficients are applied to the composite images to produce the harmonized outputs.
Specifically, the LR branch applies the coefficients queried at low resolution to $\tilde{I}_{\text{low}}$ and blends the transformed foreground with the original background using $M_{\text{low}}$ to produce $\hat{I}_{\text{low}}$, while the HR branch similarly applies the full-resolution coefficients to $\tilde{I}$ and composites with $M$ to produce the final harmonized image $\hat{I}$.
Both outputs are supervised during training, as described in Section~\ref{sec:loss}.

\subsection{Loss Functions}\label{sec:loss}

In the HR branch, the reconstruction loss $\mathcal{L}_{\text{high}}$ is computed to minimize the difference between the harmonized image $\hat{I}$ and the ground truth $I$.
To improve the performance on images with small foregrounds, we adopt the foreground-normalized MSE loss~\cite{sofiiuk2021foreground}, which is formulated as
\begin{equation}
\mathcal{L}_{\text{high}} = \frac{\sum_{i=1}^{H} \sum_{j=1}^{W}\|\hat{I}_{i,j}-I_{i,j}\|_{2}^{2}}{\max \{A_{\text{min}}, \sum_{i=1}^{H} \sum_{j=1}^{W} M_{i,j}\}}
\end{equation}
where $M_{i,j}$ indicates the foreground mask, and $A_{\text{min}}$ is a hyperparameter that stabilizes the loss when the foreground region is extremely small.

To further enhance the visual coherence between the foreground and background, a self-consistent style contrastive regularization loss~\cite{hang2022scs} $\mathcal{L}_{\text{scs-cr}}$ is incorporated in the LR branch.
A fixed pre-trained VGG-16 network~\cite{simonyan2014very} is used to extract style representations for foreground and background regions.
Specifically, this loss imposes two complementary constraints in the style space.
One pulls the foreground style of the harmonized image toward that of the ground truth while pushing it away from $K$ dynamically generated negative samples.
The other enforces the foreground-background style consistency of the harmonized image ($\mathbf{c}$) to be close to that of the ground truth ($\mathbf{c}^{+}$) and distant from those of the negative samples ($\mathbf{c}_{n}^{-}$).
The SCS-CR loss is formulated as
\begin{equation}
\begin{aligned}
\mathcal{L}_{\text{scs-cr}}= & \frac{D(\mathbf{f}, \mathbf{f}^{+})}{D(\mathbf{f}, \mathbf{f}^{+})+\sum_{n=1}^{K} D(\mathbf{f}, \mathbf{f}_{n}^{-})} \\
& +\frac{D(\mathbf{c}, \mathbf{c}^{+})}{D(\mathbf{c}, \mathbf{c}^{+})+\sum_{n=1}^{K} D(\mathbf{c}, \mathbf{c}_{n}^{-})}
\end{aligned}
\end{equation}
where $D(\cdot,\cdot)$ denotes the $\mathcal{L}_{1}$ distance.
$\mathbf{f}$ and $\mathbf{f}^{+}$ are the foreground style representations of $\hat{I}_{\text{low}}$ and $I_{\text{low}}$, respectively.
$\{\mathbf{f}_{n}^{-}\}_{n=1}^{K}$ are the foreground style representations of $K$ negative samples. 
Following the dynamic negative samples generation strategy~\cite{hang2022scs}, the first negative sample is the input composite image itself, and the remaining $K-1$ samples are generated by transferring color statistics from other foreground regions.
$\mathbf{c} = \operatorname{Gram}(\mathbf{f}, \mathbf{b}^{+})$ denotes the foreground-background style consistency between $\hat{I}_{\text{low}}$ and $I_{\text{low}}$, $\mathbf{c}^{+} = \operatorname{Gram}(\mathbf{f}^{+}, \mathbf{b}^{+})$ is the self foreground-background consistency of $I_{\text{low}}$, and $\{\mathbf{c}_{n}^{-} = \operatorname{Gram}(\mathbf{f}_{n}^{-}, \mathbf{b}^{+})\}_{n=1}^{K}$ are the corresponding consistencies for the negative samples.
Here, $\operatorname{Gram}(\cdot,\cdot)$ denotes the Gram Matrix~\cite{gatys2015texture} and $\mathbf{b}^{+}$ is the background style representation of $I_{\text{low}}$.

The overall training objective is a weighted combination of the two losses:
\begin{equation}
\mathcal{L} = \mathcal{L}_{\text{high}} + \lambda \mathcal{L}_{\text{scs-cr}}
\end{equation}
where $\lambda$ is a hyperparameter that controls the weight of $\mathcal{L}_{\text{scs-cr}}$.
The entire framework is trained in an end-to-end manner.

\begin{table*}[!htbp]
\caption{
Quantitative comparison on the full-resolution test images of the iHarmony4 dataset~\cite{cong2020dovenet}.
The best results are highlighted in dark yellow, and the second best in light yellow.
}
\label{table-result}
\centering
\begin{tabular}{c|r|cccccc|c}
\hline
Dataset   & \multicolumn{1}{c|}{Metric} & \makecell [c]{AdaInt~\cite{yang2022adaint}}  & \makecell [c]{SepLUT~\cite{yang2022seplut}} & \makecell [c]{Harmonizer~\cite{ke2022harmonizer}} & \makecell [c]{DCCF~\cite{xue2022dccf}} & \makecell [c]{PCT-Net~\cite{guerreiro2023pct}} & \makecell [c]{AICT~\cite{meng2024high}} & Our AICP \\ \hline
\multirow{4}{*}{HAdobe5k} & fMSE↓      & 216.12    & 208.11  & 196.12     & 195.54  & 149.39  & \cellcolor{lightyellow}{138.45} & \cellcolor{darkyellow}{132.81}  \\
				       & MSE↓       & 30.38     & 26.53   & 24.37      & 23.12   & 19.35   & \cellcolor{lightyellow}{17.09}  & \cellcolor{darkyellow}{16.92} \\
				       & PSNR↑      & 38.22     & 38.19   & 37.80      & 37.79   & 39.97   & \cellcolor{lightyellow}{40.32}  & \cellcolor{darkyellow}{40.62} \\ 
                          & SSIM↑      & 0.9856    & 0.9844  & 0.9339     & 0.9858  & \cellcolor{lightyellow}{0.9878}   & \cellcolor{lightyellow}{0.9878}  & \cellcolor{darkyellow}{0.9880}  \\ \hline
\multirow{4}{*}{HCOCO}    & fMSE↓      & 374.89    & 380.77  & 374.96     & 317.43  & 245.67  & \cellcolor{lightyellow}{240.62}  & \cellcolor{darkyellow}{226.48} \\
				       & MSE↓       & 21.76     & 22.43   & 20.93      & 16.85   & 12.45   & \cellcolor{lightyellow}{12.30}  & \cellcolor{darkyellow}{11.35}  \\
				       & PSNR↑      & 37.94     & 37.83   & 37.69      & 38.71   & \cellcolor{lightyellow}{39.85}   & 39.83  & \cellcolor{darkyellow}{40.21}  \\
                          & SSIM↑      & 0.9918    & 0.9912  & 0.9858     & 0.9930  & \cellcolor{lightyellow}{0.9938}   & 0.9936  & \cellcolor{darkyellow}{0.9939}  \\ \hline
\multirow{4}{*}{HDay2night} & fMSE↓    & 699.88    & 702.16  & 640.74     & 715.43  & 700.65  & \cellcolor{lightyellow}{639.00} & \cellcolor{darkyellow}{638.09} \\
				          & MSE↓     & 49.40     & 52.98   & \cellcolor{darkyellow}{37.28}      & 55.78    & 46.47   &\cellcolor{lightyellow}{42.90}  & 46.27  \\
				        & PSNR↑    & 37.42     & 37.13   & 37.15      & \cellcolor{darkyellow}{37.52}    & 37.25   & 37.50 & \cellcolor{lightyellow}{37.51}  \\ 
                            & SSIM↑    & 0.9800    & 0.9782  & 0.9548     & 0.9788  & \cellcolor{lightyellow}{0.9818}   & \cellcolor{darkyellow}{0.9819}  & \cellcolor{lightyellow}{0.9818}  \\ \hline
\multirow{4}{*}{HFlickr}  & fMSE↓      & 588.40    & 580.50  & 479.26     & 438.49  & 357.53  & \cellcolor{lightyellow}{334.11} & \cellcolor{darkyellow}{324.59} \\
				       & MSE↓       & 86.08     & 86.69   & 69.19      & 64.63   & 45.79   & \cellcolor{darkyellow}{43.74} & \cellcolor{lightyellow}{43.87}   \\
				       & PSNR↑      & 32.63     & 32.56   & 33.37      & 33.61   & 34.87   & \cellcolor{lightyellow}{35.09}   & \cellcolor{darkyellow}{35.31}  \\
                          & SSIM↑      & 0.9817    & 0.9790  & 0.9714     & 0.9844  & 0.9876  & \cellcolor{lightyellow}{0.9877} & \cellcolor{darkyellow}{0.9883}  \\ \hline
\multirow{4}{*}{All}      & fMSE↓      & 358.29    & 358.51  & 339.23     & 302.56  & 238.27  & \cellcolor{lightyellow}{228.43} & \cellcolor{darkyellow}{217.52} \\
				       & MSE↓       & 31.96     & 31.36   & 27.62      & 24.72   & 18.80   & \cellcolor{lightyellow}{17.76}  & \cellcolor{darkyellow}{17.24}  \\
				       & PSNR↑      & 37.42     & 37.34   & 37.23      & 37.85   & 39.28   & \cellcolor{lightyellow}{39.40}  & \cellcolor{darkyellow}{39.73}  \\ 
                          & SSIM↑      & 0.9887    & 0.9876  & 0.9685     & 0.9897  & \cellcolor{lightyellow}{0.9911}   & 0.9910  & \cellcolor{darkyellow}{0.9914}  \\ 
\hline
\end{tabular}
\end{table*}

\begin{figure*}[t]
\centering
\includegraphics[width=\linewidth]{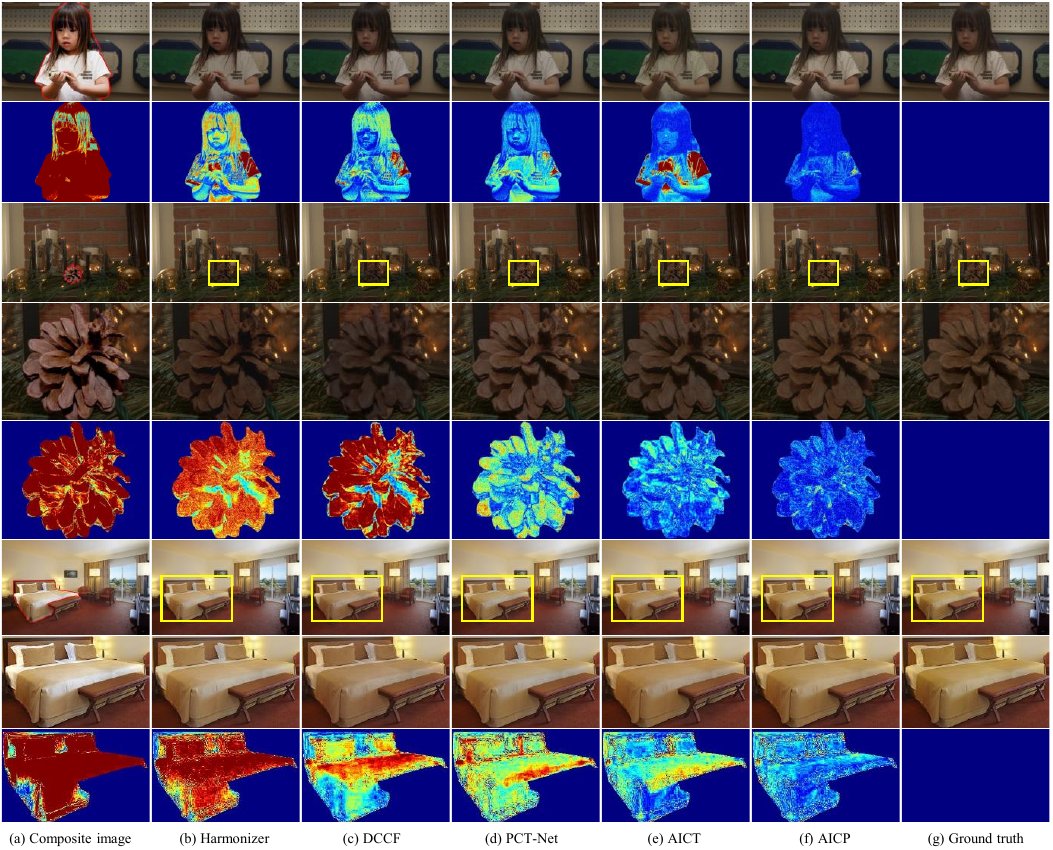}
\caption{
Qualitative comparison results and error maps on the full-resolution test images of the iHarmony4 dataset~\cite{cong2020dovenet}. 
The foreground is outlined in red in the composite images, and the regions marked with yellow boxes are magnified for better comparison.
For each sample, the top row shows the harmonized results and the bottom row shows the corresponding error maps.
In the error maps, warmer colors indicate larger errors, while cooler colors indicate smaller errors.
All error maps are normalized for display.
}
\label{fig-result}
\end{figure*}

\section{Experiments}

\subsection{Experimental Setting}

\subsubsection{Dataset and Evaluation Metrics}\label{dataset}

Following previous methods~\cite{ke2022harmonizer, xue2022dccf, guerreiro2023pct}, we train and evaluate our method on the iHarmony4 dataset~\cite{cong2020dovenet}, which consists of four subsets (HAdobe5k, HCOCO, HDay2night, and HFlickr) and includes 73,146 samples for image harmonization.
Each sample contains a composite image, a corresponding foreground mask, and a ground truth image.
The HAdobe5k, HCOCO, HDay2night, and HFlickr subsets consist of 2,160, 4,283, 133, and 828 test images, respectively, with corresponding training sets of 19,437, 38,545, 311, and 7,449 samples.
These subsets have resolutions ranging from $312 \times 230$ to $6048 \times 4032$ pixels.
Images in the HCOCO, HDay2night, and HFlickr subsets have both width and height below $1024$ pixels, whereas the HAdobe5k subset contains high-resolution images with at least one dimension exceeding $1024$ pixels.

We also train and evaluate our method on the ccHarmony dataset~\cite{niu2023deep}, which is constructed by transferring each image across different illumination conditions to simulate natural illumination variations.
This dataset contains 3,080 training samples and 1,180 test samples, each including a composite image, a corresponding foreground mask, and a ground truth image.
Its image resolutions range from $813 \times 381$ to $6000 \times 3253$ pixels.

We further evaluate our method on a real composite dataset~\cite{cong2022high}, which consists of 100 test samples.
This dataset combines foreground regions from different light fields with background regions, posing a significant challenge, and its resolutions range from $1024 \times 1024$ to $6016 \times 4000$ pixels.
Each sample contains only a composite image and a corresponding foreground mask, without ground truth images.
Note that all datasets used in our experiments are publicly available.

For quantitative performance metrics, we calculate the Mean Square Error (MSE), foreground Mean Square Error (fMSE), Peak Signal-to-Noise Ratio (PSNR), and Structural Similarity Index (SSIM) for each image.
We then report the average values for the entire dataset and for each specific subset.
While MSE serves as a crucial metric, it tends to be biased towards images with larger foreground regions due to the wide variation in foreground sizes across the dataset.
This limitation makes MSE less reliable for comprehensive image quality assessment.
In contrast, fMSE focuses specifically on the foreground region, offering a more balanced evaluation of harmonization quality, making it a more suitable primary metric for our analysis~\cite{guerreiro2023pct}.

\subsubsection{Implementation Details}\label{implementation}

For the iHarmony4 dataset~\cite{cong2020dovenet}, our network is trained from scratch using the Adam optimizer with $\beta_{1}=0.9$, $\beta_{2}=0.999$, and $\epsilon=10^{-8}$.
The initial learning rate is set to $5 \times 10^{-5}$ and kept constant for the first 50 epochs, then linearly decayed to zero over the next 50 epochs.
The network is trained for 100 epochs with a total batch size of 4 on two NVIDIA 3090 GPUs.
For the network design, the number of knot points is set to $N=9$, resulting in a parameter map $P$ with $C_{P} = 12N = 108$ channels.
The low-resolution branch operates at $H' = W' = 256$ and produces a latent feature map $T$ with $C=32$ channels.
For the loss function, $A_{\min}$ in the foreground-normalized MSE loss is set to 1000, and the weight $\lambda$ for the SCS-CR loss is set to 0.01.
The number of negative samples for SCS-CR is set to $K=3$.
The style representations are extracted using a fixed pre-trained VGG-16 network~\cite{simonyan2014very} at the \texttt{relu4\_3} layer.
During training, the high-resolution branch takes the original image as input, except for the HAdobe5k subset, whose maximum side is limited to 2048 pixels due to memory constraints.
For the ccHarmony dataset~\cite{niu2023deep}, we initialize the network with the weights trained on iHarmony4 and fine-tune the entire network for 20 epochs with the same hyper-parameters.
To augment training samples, we randomly crop the composite image with a crop ratio uniformly sampled from $[0.5, 1.0]$ and apply random horizontal flipping.
Our network is implemented using the PyTorch framework.

\subsection{Comparisons to the State-of-the-Art Methods}\label{comparison}

We evaluate AICP on the full-resolution test images of the iHarmony4 dataset~\cite{cong2020dovenet}.
Among existing high-resolution harmonization methods with publicly available implementations, we select Harmonizer~\cite{ke2022harmonizer}, DCCF~\cite{xue2022dccf}, and PCT-Net~\cite{guerreiro2023pct} as our primary baselines, and additionally compare against AICT~\cite{meng2024high}.
For fair comparison, since Xue et al.~\cite{xue2022dccf} do not provide fMSE and SSIM values, we evaluate DCCF by running the provided official code.
Guerreiro et al.~\cite{guerreiro2023pct} propose two architectures for PCT-Net. We choose the ViT-based network because it demonstrates better performance.
We also include AdaInt~\cite{yang2022adaint} and SepLUT~\cite{yang2022seplut}, two LUT-based image enhancement methods modified and trained from scratch on iHarmony4 for image harmonization.
Unlike these two methods that fuse pre-trained LUTs for global RGB-to-RGB transformations, AICP dynamically predicts the entire LUTs and performs position-dependent pixel-wise color transformations at full resolution.

\textbf{iHarmony4 at Full Resolution.}
The quantitative comparison results on the full-resolution test images are shown in Table~\ref{table-result}.
AICP outperforms other methods on most metrics.
On the full iHarmony4 dataset, AICP reduces fMSE from 228.43 to 217.52 and MSE from 17.76 to 17.24 compared to AICT, while improving PSNR from 39.40 to 39.73 and SSIM from 0.9910 to 0.9914.
On the HDay2night subset, while AICP achieves the best fMSE (638.09), it performs slightly weaker than Harmonizer and AICT in terms of overall MSE.
This can be attributed to the combination of small training data and drastic global illumination shifts.
Because AICP provides higher local degrees of freedom through pixel-wise affine coefficients and position-dependent adaptive intervals, it is more prone to over-fitting with limited training data, whereas global adjustment methods benefit from stronger inductive bias dominated by global illumination changes.
Fig.~\ref{fig-result} presents qualitative results on the full-resolution test images of the iHarmony4 dataset~\cite{cong2020dovenet}.
Compared to competing methods, AICP more effectively removes foreground color casts and reconciles local illumination transitions with the surrounding background, yielding lower visual error maps while preserving fine high-resolution textures without boundary artifacts.

\begin{table*}[!htbp]
\caption{
Quantitative comparison on the iHarmony4 dataset~\cite{cong2020dovenet} at a $256 \times 256$ resolution.
The best results are highlighted in dark yellow, and the second best in light yellow.
}
\label{table-result-low}
\centering
\resizebox{\linewidth}{!}{
\begin{tabular}{l|ccc|ccc|ccc|ccc|ccc}
\hline
\multirow{2}{*}{Method} & \multicolumn{3}{c|}{HAdobe5k} & \multicolumn{3}{c|}{HCOCO} & \multicolumn{3}{c|}{HDay2night} & \multicolumn{3}{c|}{HFlickr} & \multicolumn{3}{c}{All} \\
					& fMSE↓           & MSE↓           & PSNR↑          & fMSE↓           & MSE↓           & PSNR↑          & fMSE↓           & MSE↓           & PSNR↑          & fMSE↓           & MSE↓           & PSNR↑          & fMSE↓           & MSE↓           & PSNR↑          \\ \hline
DoveNet~\cite{cong2020dovenet}                 & 380.39          & 52.32          & 34.34          & 551.01          & 36.72          & 35.83          & 1075.71         & 54.05          & 35.18          & 827.03          & 133.14         & 30.21          & 549.96          & 52.36          & 34.75          \\
BargainNet~\cite{cong2021bargainnet}  & 279.66          & 39.94          & 35.34          & 397.85          & 24.84          & 37.03          & 835.63          & 50.98          & 35.67          & 698.40          & 97.32          & 31.34          & 405.23          & 37.82          & 35.88          \\
IIH~\cite{guo2021intrinsic}  & 284.21          & 43.02          & 35.20          & 416.38          & 24.92          & 37.16          & 797.04          & 55.53          & 35.96          & 716.60          & 105.13         & 31.34          & 400.29          & 38.71          & 35.90          \\
DHT~\cite{guo2021image}   & 265.11          & 38.53          & 36.88          & 299.30          & 16.89          & 38.76          & 704.42          & 53.01          & 37.10          & 515.45          & 74.51          & 33.13          & 320.78          & 30.30          & 37.55          \\
DHT+~\cite{guo2023transformer}                   & 242.56          & 36.83          & 37.17          & 274.66          & 14.98          & 39.22          & 736.58          & 49.67          & 36.38          & 471.06          & 67.88          & 33.55          & 295.56          & 27.89          & 37.94          \\
iS$^{2}$AM~\cite{sofiiuk2021foreground}   & 173.96          & 21.88          & 38.08          & 266.19          & 16.48          & 39.16          & 590.97    & 40.59          & 37.72          & 443.65          & 69.67          & 33.56          & 264.96          & 24.44          & 38.19          \\
iDIH+HRNet~\cite{sofiiuk2021foreground}              & N/A             & 21.36          & 37.35          & N/A             & 14.01          & 39.64    & N/A             & 50.61          & 37.68          & N/A             & 60.41    & 34.03          & 252.00 & 22.00          & 38.31          \\
CDTNet~\cite{cong2022high}   & N/A             & 20.62 & 38.24          & N/A             & 16.25          & 39.15          & N/A             & \cellcolor{lightyellow}{36.72}    & 37.95          & N/A             & 68.61          & 33.55          & 252.05    & 23.75          & 38.23          \\
S2CRNet~\cite{liang2022spatial}   & N/A             & 34.91          & 36.42          & N/A             & 23.22          & 38.48          & N/A             & 51.67          & 36.81          & N/A             & 98.73          & 32.38          & N/A             & 35.58          & 37.18          \\
Harmonizer~\cite{ke2022harmonizer}      & 170.05          & 21.89          & 37.64          & 298.42          & 17.34          & 38.77          & \cellcolor{lightyellow}{542.07} & \cellcolor{darkyellow}{33.14} & 37.56          & 434.06          & 64.81          & 33.63          & 280.51          & 24.26          & 37.84          \\
DCCF~\cite{xue2022dccf}   & 172.49          & 23.43          & 37.18          & 272.10          & 14.87          & 39.52          & 655.46          & 45.09          & 38.08 & 411.56    & 61.42          & 33.84          & 265.52          & 22.05          & 38.50          \\
Sg-MHH~\cite{ren2022semantic}  & N/A             & 22.04          & 38.64          & N/A             & 13.95    & 39.14          & N/A             & 43.57          & 36.86          & N/A             & 59.03          & 34.00    & N/A             & {21.89}    & 38.38          \\
SCS-Co~\cite{hang2022scs}   & 165.48    & 21.01    & 38.29          & 245.54 & 13.58 & 39.88 & 606.80          & 41.75          & 37.83          & 393.72 & 55.83 & 34.22 & 248.86          & 21.33 & 38.75    \\
PCT-Net~\cite{guerreiro2023pct}  & 157.24          & 21.25          & 39.97    & 208.26          & \cellcolor{lightyellow}{10.72}          & \cellcolor{lightyellow}{40.78}          & 654.81          & 44.74         & 37.65          & 341.10          & \cellcolor{lightyellow}{44.30}          & 35.13          & 216.25          & 18.16          & 39.85          \\ 
GKNet~\cite{shen2023learning}  & 138.22          & 17.84          & 39.97    & 222.31          & 12.95          & 40.32          & 546.06          & 42.76         & \cellcolor{darkyellow}{38.47}          & 372.90          & 57.58          & 34.45          & 220.44          & 19.90          & 39.53          \\
GiftNet~\cite{niu2023deep}  & 143.96          & 18.35          & 38.76    & 229.68          & 12.70          & 39.91          & 566.47          & 38.28         & 37.81          & 360.08          & 54.33          & 34.44          & 225.30          & 19.46          & 38.92          \\
LCS~\cite{xu2023learning}  & 154.82          & 20.11          & 38.93    & 217.55          & 11.27          & 39.94          & 587.44          & 39.79         & \cellcolor{lightyellow}{38.42}          & 386.12          & 54.20          & 34.76          & 238.19          & 20.77          & 39.36          \\ 
H-CDM~\cite{li2025image}           & 179.86   & 21.76   &  38.72  & 228.55    & 14.23          & 39.68          & \cellcolor{darkyellow}{525.39}          & 39.53          & 38.22    & 332.96    & 57.06    & 34.65          & 231.35          & 24.00          & 38.81 \\	                
FRIH~\cite{peng2024frih}           & N/A & 23.61          & 37.69 & N/A    & 15.05          & 39.35          & N/A          & 42.78          & 37.89    & N/A          & 68.93          & 33.48          & N/A          & 23.98          & 38.19 \\	
AICT~\cite{meng2024high}           & \cellcolor{lightyellow}{133.15} & \cellcolor{lightyellow}{16.50}          & \cellcolor{lightyellow}{40.55} & \cellcolor{lightyellow}{206.24}    & 10.74          & 40.68          & 594.92          & 41.27          & 37.93    & \cellcolor{lightyellow}{320.45}          & \cellcolor{darkyellow}{42.58}          & \cellcolor{lightyellow}{35.33}          & \cellcolor{lightyellow}{204.67}          & \cellcolor{lightyellow}{16.53}          & \cellcolor{lightyellow}{39.99} \\ \hline
Our AICP           & \cellcolor{darkyellow}{128.45} & \cellcolor{darkyellow}{16.44}          & \cellcolor{darkyellow}{40.84} & \cellcolor{darkyellow}{192.08}    & \cellcolor{darkyellow}{9.75}          & \cellcolor{darkyellow}{41.14}          & 592.64          & 44.56          & 37.97    & \cellcolor{darkyellow}{310.55}          & \cellcolor{darkyellow}{42.58}          & \cellcolor{darkyellow}{35.55}          & \cellcolor{darkyellow}{193.96}          & \cellcolor{darkyellow}{16.00}          & \cellcolor{darkyellow}{40.37} \\
\hline
\end{tabular}
}
\end{table*}

\begin{table}[!t]
\caption{
Quantitative comparison on the HAdobe5k subset of iHarmony4~\cite{cong2020dovenet} at a $2048 \times 2048$ resolution.
The best results are highlighted in dark yellow, and the second best in light yellow.
}
\label{table-result-2048}
\centering
\begin{tabular}{l|cccc}
\hline
Method                                  & fMSE↓           & MSE↓           & PSNR↑         & SSIM↑   \\ \hline
iS$^{2}$AM~\cite{sofiiuk2021foreground} & 271.59          & 46.37          & 36.57         & 0.9838 \\
AdaInt~\cite{yang2022adaint}        & 221.90          & 31.09          & 38.10         & 0.9847 \\
SepLUT~\cite{yang2022seplut}        & 216.15          & 27.03          & 37.98         & 0.9834 \\	
CDTNet-512~\cite{cong2022high}          & 159.13          & 23.35          & 38.45         & 0.9853 \\
Harmonizer~\cite{ke2022harmonizer}      & 208.93          & 27.79          & 36.58         & 0.8992 \\
DCCF~\cite{xue2022dccf}                 & 197.23          & 23.00          & 38.34         & 0.9851 \\
PCT-Net~\cite{guerreiro2023pct}         & 156.56    & \cellcolor{lightyellow}{20.38}    & 39.83         & 0.9870 \\
AICT~\cite{meng2024high}                & \cellcolor{lightyellow}{147.99} & \cellcolor{darkyellow}{17.92} & \cellcolor{lightyellow}{40.07}       &  \cellcolor{lightyellow}{0.9871}     \\ \hline
Our AICP                                & \cellcolor{darkyellow}{140.98}    & \cellcolor{darkyellow}{17.92} & \cellcolor{darkyellow}{40.41}       &  \cellcolor{darkyellow}{0.9872}     \\ \hline
\end{tabular}
\end{table}

\textbf{iHarmony4 at $256 \times 256$.}
We further evaluate the harmonization performance at a low resolution of $256 \times 256$, as shown in Table~\ref{table-result-low}.
AICP achieves the best performance on the full dataset, reducing fMSE from 204.67 to 193.96 and improving PSNR from 39.99 to 40.37 compared with AICT.
On the HAdobe5k, HCOCO, and HFlickr subsets, AICP consistently achieves the best results across all metrics.
On the HDay2night subset, AICP remains competitive but does not achieve the best performance, which is consistent with the observation at full resolution and can be attributed to the limited training samples in this subset.

\begin{table}[!t]
\caption{
Quantitative comparison on the HAdobe5k subset of iHarmony4~\cite{cong2020dovenet} at a $1024 \times 1024$ resolution.
The best results are highlighted in dark yellow, and the second best in light yellow.
}
\label{table-result-1024}
\centering
\begin{tabular}{l|cccc}
\hline
Method    								& fMSE↓           & MSE↓           & PSNR↑              & SSIM↑    \\ \hline
pix2pixHD~\cite{wang2018high}        	& 332.43          & 63.45          & 31.64              & 0.9135  \\
CRD~\cite{chen2017photographic}      	& 259.28          & 90.11          & 29.77              & 0.8225 \\
HiDT~\cite{anokhin2020high}          	& 1501.93         & 265.32         & 29.95              & 0.9628  \\
DoveNet~\cite{cong2020dovenet}       	& 312.88          & 51.00          & 34.81              & 0.9729  \\
S$^{2}$AM~\cite{cun2020improving}       & 262.39          & 47.01          & 35.68              & 0.9784  \\
IIH~\cite{guo2021intrinsic}    		    & 417.33          & 56.34          & 34.69              & 0.9471  \\
RainNet~\cite{ling2021region}           & 305.17          & 42.56          & 36.61              & 0.9844  \\
iS$^{2}$AM~\cite{sofiiuk2021foreground} & 168.85          & 25.03          & 38.29              & 0.9846 \\
CDTNet-256~\cite{cong2022high}          & \cellcolor{darkyellow}{152.13} & 21.24          & 38.77              & \cellcolor{darkyellow}{0.9868} \\
AdaInt~\cite{yang2022adaint}            & 235.86          & 31.75          & 37.81              & 0.9837 \\
SepLUT~\cite{yang2022seplut}            & 224.99          & 27.41          & 37.75              & 0.9826 \\		
Harmonizer~\cite{ke2022harmonizer}      & 229.17          & 32.67          & 35.75              & 0.9081 \\
DCCF~\cite{xue2022dccf}                 & 196.41          & 22.63          & 38.39              & 0.9846 \\
PCT-Net~\cite{guerreiro2023pct}         & 171.04          & 22.57          & 39.39              & 0.9860 \\
AICT~\cite{meng2024high}      	        & 156.81        & \cellcolor{darkyellow}{19.50}    & \cellcolor{lightyellow}{39.67} & 0.9864 \\ \hline
Our AICP                           & \cellcolor{lightyellow}{153.12} & \cellcolor{lightyellow}{19.58} & \cellcolor{darkyellow}{39.91}    & \cellcolor{lightyellow}{0.9865} \\ \hline
\end{tabular}
\end{table}

\begin{table}[!t]
\caption{		
Quantitative comparison on the full-resolution test images of the ccHarmony dataset~\cite{niu2023deep}.
The best results are highlighted in dark yellow, and the second best in light yellow.
}
\label{table-result-cc}
\centering
\begin{tabular}{l|cccc}
\hline
Method                               & fMSE↓           & MSE↓           & PSNR↑         & SSIM↑ \\ \hline
AdaInt~\cite{yang2022adaint}         & 366.39          & 41.29          & 36.75         & 0.9901 \\
SepLUT~\cite{yang2022seplut}         & 241.29          & 26.02          & 37.90         & 0.9889 \\		
Harmonizer~\cite{ke2022harmonizer}   & 298.10          & 33.88          & 36.47         & 0.9680 \\
DCCF~\cite{xue2022dccf}              & 321.91          & 34.87          & 36.19         & 0.9900 \\
PCT-Net~\cite{guerreiro2023pct}      & 247.84          & 26.27          & 38.10         & 0.9914 \\
AICT~\cite{meng2024high}     & \cellcolor{lightyellow}{237.53}  & \cellcolor{lightyellow}{24.50} & \cellcolor{lightyellow}{38.33} & \cellcolor{lightyellow}{0.9919} \\ \hline
Our AICP                        & \cellcolor{darkyellow}{223.60}    & \cellcolor{darkyellow}{22.28} & \cellcolor{darkyellow}{38.96}  & \cellcolor{darkyellow}{0.9929} \\ \hline
\end{tabular}
\end{table}

\begin{table}[!t]
\caption{		
Quantitative comparison on the test set of the ccHarmony dataset~\cite{niu2023deep} at a $256 \times 256$ resolution.
The best results are highlighted in dark yellow, and the second best in light yellow.
}
\label{table-result-cc-256}
\centering
\begin{tabular}{l|cccc}
\hline
Method                                  & fMSE↓           & MSE↓           & PSNR↑         & SSIM↑  \\ \hline
DoveNet~\cite{cong2020dovenet}          & 880.94          & 110.84         & 31.64         & 0.8231 \\
RainNet~\cite{ling2021region}           & 519.32          & 58.11          & 34.78         & 0.8665 \\
IIH~\cite{guo2021intrinsic}             & 636.28          & 83.72          & 33.64         & 0.7640 \\
DHT~\cite{guo2021image}                & 514.47          & 55.73          & 35.07         & 0.8203 \\
iS$^{2}$AM~\cite{sofiiuk2021foreground} & 264.84          & 28.83          & 36.05         & 0.9096 \\
CDTNet~\cite{cong2022high}              & 264.51          & 27.87          & 36.62         & 0.9225 \\
AdaInt~\cite{yang2022adaint}            & 360.01          & 40.84          & 36.89         & 0.9894 \\
SepLUT~\cite{yang2022seplut}            & 235.90          & 25.62          & 38.05         & 0.9894 \\	
Harmonizer~\cite{ke2022harmonizer}      & 402.09          & 43.31          & 34.68         & 0.8951 \\
DCCF~\cite{xue2022dccf}                 & 259.83          & 29.25          & 36.62         & 0.9094 \\
GiftNet~\cite{niu2023deep}              & 235.20          & 24.55          & 37.59         & 0.9322  \\
AICT~\cite{meng2024high}  & \cellcolor{lightyellow}{232.66}  & \cellcolor{lightyellow}{24.14} & \cellcolor{lightyellow}{38.46} & \cellcolor{lightyellow}{0.9913} \\ \hline
Our AICP                  & \cellcolor{darkyellow}{219.52}   & \cellcolor{darkyellow}{22.02}  & \cellcolor{darkyellow}{39.09}  & \cellcolor{darkyellow}{0.9924} \\ \hline
\end{tabular}
\end{table}

\textbf{HAdobe5k at Higher Resolutions.}
We further evaluate the harmonization performance on the HAdobe5k subset at higher resolutions.
As shown in Table~\ref{table-result-2048}, at a $2048 \times 2048$ resolution, AICP achieves the best performance across all metrics, reducing fMSE from 147.99 to 140.98 and improving PSNR from 40.07 to 40.41 compared with AICT.
At a $1024 \times 1024$ resolution, as shown in Table~\ref{table-result-1024}, AICP achieves the best PSNR of 39.91 and performs competitively on other metrics, ranking second in fMSE, MSE, and SSIM.
Notably, AICP is trained only once on the iHarmony4 dataset and can be directly evaluated at any resolution without retraining.
This flexibility stems from our formulation where the parameter network predicts resolution-agnostic LUTs, which are subsequently queried by the CUDA kernel at the target resolution.
In contrast, resolution-specific methods such as CDTNet~\cite{cong2022high} require training separate models for different resolutions (e.g., CDTNet-256 and CDTNet-512).
These results demonstrate the strong effectiveness and practical flexibility of AICP at different high resolutions.

\begin{figure*}[t]
\centering
\includegraphics[width=\linewidth]{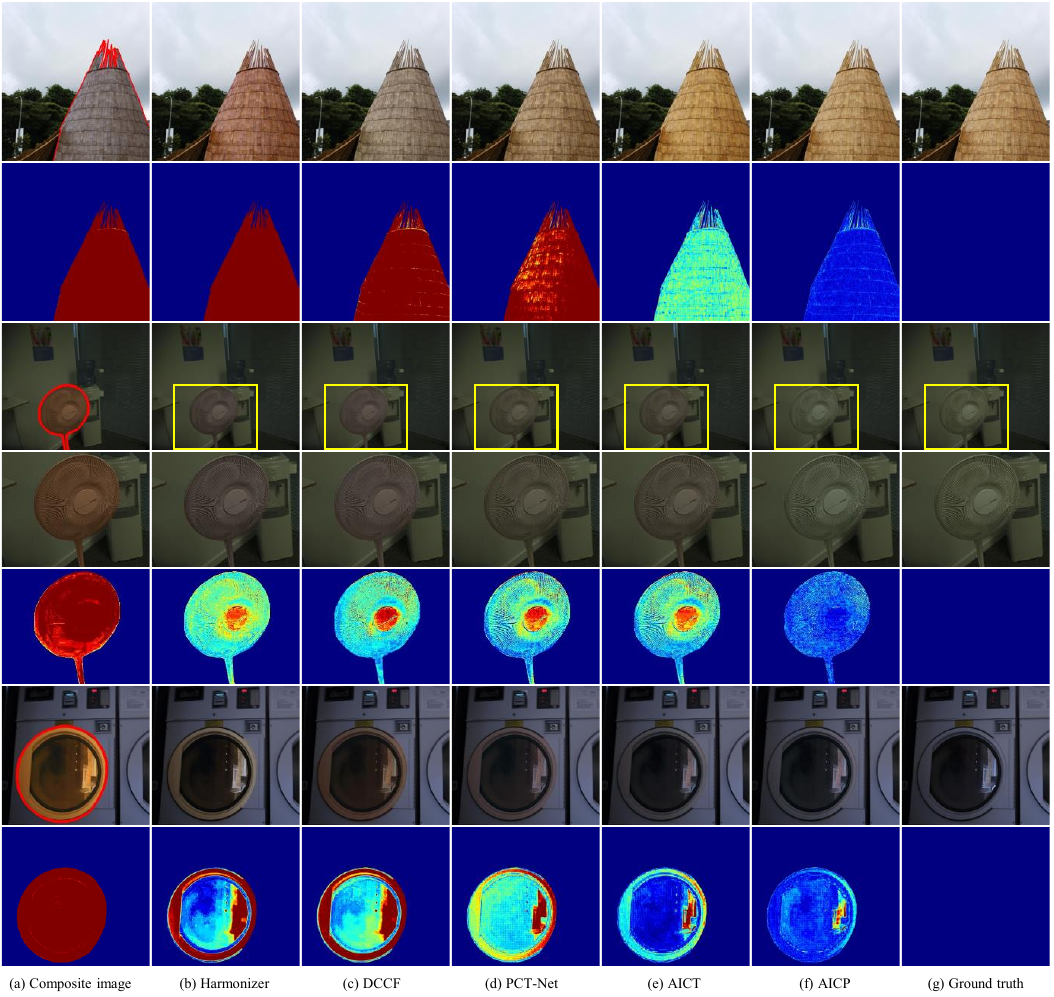}
\caption{
Qualitative comparison results and error maps on the full-resolution test images of the ccHarmony dataset~\cite{niu2023deep}.
The foreground is outlined in red in the composite images, and the regions marked with yellow boxes are magnified for better comparison.
For each sample, the top row shows the harmonized results and the bottom row shows the corresponding error maps.
In the error maps, warmer colors indicate larger errors, while cooler colors indicate smaller errors.
All error maps are normalized for display.
}
\label{fig-result-CC}
\end{figure*}

\textbf{ccHarmony.}
To further demonstrate the generalization ability of our method across different illumination conditions, we present the quantitative comparison results on the ccHarmony dataset~\cite{niu2023deep}.
As shown in Table~\ref{table-result-cc}, at the full resolution, AICP achieves state-of-the-art performance across all metrics, reducing the fMSE from 237.53 to 223.60 and improving the PSNR from 38.33 to 38.96 compared with AICT.
Furthermore, as shown in Table~\ref{table-result-cc-256}, AICP also demonstrates consistent superiority at a $256 \times 256$ resolution, reducing the fMSE from 232.66 to 219.52 and improving the PSNR from 38.46 to 39.09.
These improvements suggest that AICP effectively captures local nonlinear color variations induced by complex illumination changes.
Finally, Fig.~\ref{fig-result-CC} presents the qualitative comparisons, further demonstrating that AICP produces more harmonious results than other methods under varying illumination conditions.

\subsection{Real Composite Images}\label{real-images}

To evaluate the real-world generalization ability of AICP, we directly apply the model trained on iHarmony4 to a real composite dataset~\cite{cong2022high} of 100 images without fine-tuning.
Since this dataset lacks ground truth, we evaluate the performance qualitatively and through a user study.

\begin{figure*}[!t]
\centering
\includegraphics[width=\linewidth]{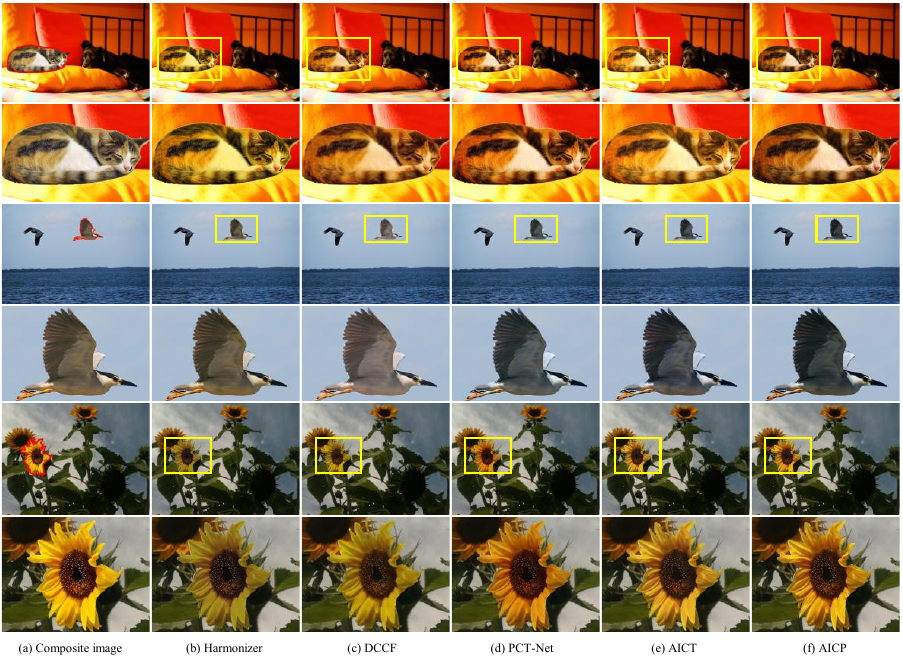}
\caption{
Qualitative comparison results against state-of-the-art methods on the real composite dataset~\cite{cong2022high}.
The foreground is outlined in red in the composite images, and the regions marked with yellow boxes are magnified for better comparison.
Since no ground truth is available for this dataset, only visual comparisons are provided.
}
\label{fig-result-real}
\end{figure*}

\textbf{Qualitative Comparison.}
Fig.~\ref{fig-result-real} presents the visual comparisons on the real composite dataset~\cite{cong2022high}, where the foreground and background are captured under significantly different lighting conditions.
As shown in the figure, AICP produces more visually harmonious and coherent results compared to the state-of-the-art methods, seamlessly blending the foreground with the background.

\begin{table*}[!t]
\caption{User study results via the Bradley-Terry model on the real composite dataset~\cite{cong2022high}.}
\label{table-bt-score}
\centering
\begin{tabular}{l|cccccc}
\hline
Method & Composite & Harmonizer~\cite{ke2022harmonizer} & DCCF~\cite{xue2022dccf} & PCT-Net~\cite{guerreiro2023pct} & AICT~\cite{meng2024high} & Our AICP \\
\hline
B-T Score↑ & -0.876 & -0.123 & -0.079 & 0.130 & 0.394 & 0.554 \\
\hline
\end{tabular}
\end{table*}

\textbf{User Study.}
Following the protocol in~\cite{cong2022high}, pairwise comparisons are generated for each of the 100 real images among the original composite, 4 competitive baselines~\cite{ke2022harmonizer,xue2022dccf,guerreiro2023pct,meng2024high}, and our AICP.
A total of 20 volunteers participate in the evaluation, each participant was asked to select the more visually harmonious image in each pair, yielding 30,000 pairwise judgments in total.
The Bradley-Terry (B-T) model~\cite{bradley1952rank,lai2016comparative} is employed to derive the global ranking of all methods, with the results summarized in Table~\ref{table-bt-score}.
AICP achieves the highest B-T score, outperforming the second-best method AICT.
This demonstrates that AICP not only excels in objective metrics but also delivers more perceptually pleasing results in challenging real-world scenarios.

\subsection{Ablation Studies}\label{ablation}

We conduct ablation studies on the full-resolution iHarmony4 dataset~\cite{cong2020dovenet} to validate the effectiveness of each component of AICP.
All variants are trained with the same settings as the full model, and the results are reported in Table~\ref{table-ablation}.

\begin{table}[!t]
\caption{
Ablation studies on the full-resolution iHarmony4 dataset~\cite{cong2020dovenet}.
The best results are highlighted in dark yellow.
}
\label{table-ablation}
\centering
\begin{tabular}{l|cccc}
\hline
Method & fMSE↓  & MSE↓   & PSNR↑  & SSIM↑  \\ \hline
Direct RGB                        & 242.44 & 18.96  & 39.27  & 0.9909 \\ \hline
w/o Interval Learning             & 232.42 & 17.75  & 39.49  & 0.9912 \\
Cascaded LUT                      & 223.63 & 17.36  & 39.68  & \cellcolor{darkyellow}{0.9914} \\
Interval on $y$                   & 223.96 & 17.61  & 39.66  & 0.9913 \\ \hline
w/o Bias                          & 248.34 & 18.96  & 39.20  & 0.9908 \\
w/o Scaling                       & 236.10 & 18.48  & 39.40  & 0.9911 \\
Mul. Only                         & 249.70 & 19.67  & 39.10  & 0.9901 \\ \hline
Our AICP     & \cellcolor{darkyellow}{217.52}   & \cellcolor{darkyellow}{17.24}  & \cellcolor{darkyellow}{39.73}  & \cellcolor{darkyellow}{0.9914}        \\
\hline
\end{tabular}
\end{table}

\textbf{Parameterization.}
We first replace affine coefficients with direct RGB prediction at each knot, denoted as ``Direct RGB''.
This variant follows the design of AICT~\cite{meng2024high}, which regresses color values instead of transformation coefficients.
As shown in Table~\ref{table-ablation}, replacing the affine parameterization with direct color regression increases the fMSE from 217.52 to 242.44, and decreases both PSNR and SSIM.
This demonstrates that predicting transformation coefficients in the parameter space is more effective than directly regressing color values, as the parameter space contains less high-frequency content and thus introduces fewer interpolation errors.

\textbf{Interval Learning.}
Three variants are evaluated to validate the adaptive interval learning.
The first variant uses uniform sampling, denoted as ``w/o Interval Learning''.
Without adaptive allocation, the fMSE increases to 232.42 (+6.9\%) and the PSNR degrades, showing that adaptively allocating the representational capacity based on local color distributions is beneficial.
The second variant replaces our directly predicted intervals with the cascaded LUT design of AICT~\cite{meng2024high}, denoted as ``Cascaded LUT''.
This variant approximates non-uniform sampling indirectly through two cascaded LUTs.
As shown in Table~\ref{table-ablation}, replacing direct interval prediction with the cascaded design degrades all metrics except SSIM.
Moreover, the cascaded design requires two LUTs, resulting in higher memory consumption and longer inference time, whereas AICP achieves better foreground quality with a single LUT.
A detailed efficiency comparison between the cascaded design and AICP is provided in Section~\ref{efficiency}.
The third variant applies the adaptive intervals to the spatial $y$ dimension instead of the color dimension, denoted as ``Interval on $y$''.
This configuration yields an fMSE of 223.96 (+3.0\%), confirming that the color dimension is the appropriate place for adaptive allocation, since color non-linearities are the primary source of inharmony.

\textbf{Affine Transformation.}
Finally, we investigate the necessity of each component in the affine transformation.
Removing the bias term ($\mathbf{b}$) is denoted as ``w/o Bias'', fixing the scaling matrix to the identity ($A = I$) is denoted as ``w/o Scaling'', and replacing the full affine transformation with channel-wise scaling without bias is denoted as ``Mul. Only''.
As shown in Table~\ref{table-ablation}, removing the bias term increases the fMSE to 248.34 (+14.2\%), a substantial degradation among the variants.
This suggests that the bias plays a critical role in adjusting the overall brightness and tone of the foreground, which is essential when the foreground and background are captured under different lighting conditions.
Removing the scaling matrix also degrades performance, with an fMSE of 236.10 (+8.5\%), indicating that additive bias adjustments alone are insufficient to model complex illumination and cross-channel color shifts.
When the affine transformation is further simplified to a pure multiplication, the fMSE increases to 249.70 (+14.8\%) and the SSIM drops to 0.9901, the worst among all variants.
This confirms that a complete affine transformation, which combines both scaling and bias while modeling cross-channel dependencies, is necessary for accurate color harmonization.

\begin{table}[!t]
\caption{
Hyper-parameter analyses on the full-resolution iHarmony4 dataset~\cite{cong2020dovenet}.
The number of knots $N$, the SCS-CR weight $\lambda$, and the form of the reconstruction loss are evaluated.
The best results are highlighted in dark yellow.
}
\label{table-hyper-parameter}
\centering
\begin{tabular}{l|cccc}
\hline
Setting & fMSE↓ & MSE↓ & PSNR↑ & SSIM↑ \\
\hline
$N=7$ & 232.06 & 18.57 & 39.49 & 0.9912 \\
$N=8$ & 230.87 & 17.76 & 39.49 & 0.9913 \\
$N=10$ & 221.76 & \cellcolor{darkyellow}{17.20} & \cellcolor{darkyellow}{39.73} & \cellcolor{darkyellow}{0.9914} \\
$N=11$ & 222.35 & 17.27 & 39.72 & \cellcolor{darkyellow}{0.9914} \\
\hline
$\lambda=0$ & 251.12 & 20.04 & 39.13 & 0.9909 \\
w/ Standard MSE & 232.21 & 17.99 & 39.57 & 0.9911 \\
\hline
Our AICP & \cellcolor{darkyellow}{217.52} & 17.24 & \cellcolor{darkyellow}{39.73} & \cellcolor{darkyellow}{0.9914} \\
\hline
\end{tabular}
\end{table}

\subsection{Hyper-parameter Analysis}\label{hyper-parameter}

We analyze the key hyper-parameters of AICP on the full-resolution iHarmony4 dataset~\cite{cong2020dovenet}, including the number of knots $N$, the weight of the SCS-CR loss $\lambda$, and the form of the reconstruction loss.
The results are reported in Table~\ref{table-hyper-parameter}.
By default, AICP uses $N=9$, $\lambda=0.01$, and the foreground-normalized MSE.

\textbf{Number of knots $N$.}
The number of knots controls the representational capacity of the LUTs.
We vary $N$ from 7 to 11.
When $N$ is smaller than 9, the model capacity is insufficient to capture complex color transformations, leading to a noticeable degradation in all metrics.
When $N$ increases to 10 and 11, the performance starts to saturate or slightly degrade (e.g., fMSE increases to 221.76 and 222.35, respectively).
This is because an overly large $N$ introduces redundant parameters and makes the network harder to optimize, which may lead to overfitting.
Although $N=10$ achieves a marginally lower MSE (17.20 vs. 17.24) and comparable PSNR, it yields a significantly worse fMSE compared to our default setting.
Since fMSE directly measures the harmonization quality within the foreground and is less biased by the varying foreground sizes, we adopt $N=9$ as the default to strike an optimal balance between performance and model size.

\textbf{Loss functions.}
We first evaluate the effect of the SCS-CR loss by setting $\lambda=0$.
Without this contrastive regularization, the performance degrades across all metrics (e.g., fMSE increases to 251.12), confirming its effectiveness in enhancing foreground-background visual coherence.
We then investigate the necessity of the foreground-normalized MSE.
When replacing it with a standard MSE, the performance drops significantly, particularly in fMSE (from 217.52 to 232.21).
This demonstrates that normalizing the reconstruction loss by the foreground area is crucial, as it prevents the loss from being dominated by large background regions and ensures effective training for images with varying foreground sizes.

\begin{figure*}[!t]
\centering
\includegraphics[width=1.0\linewidth]{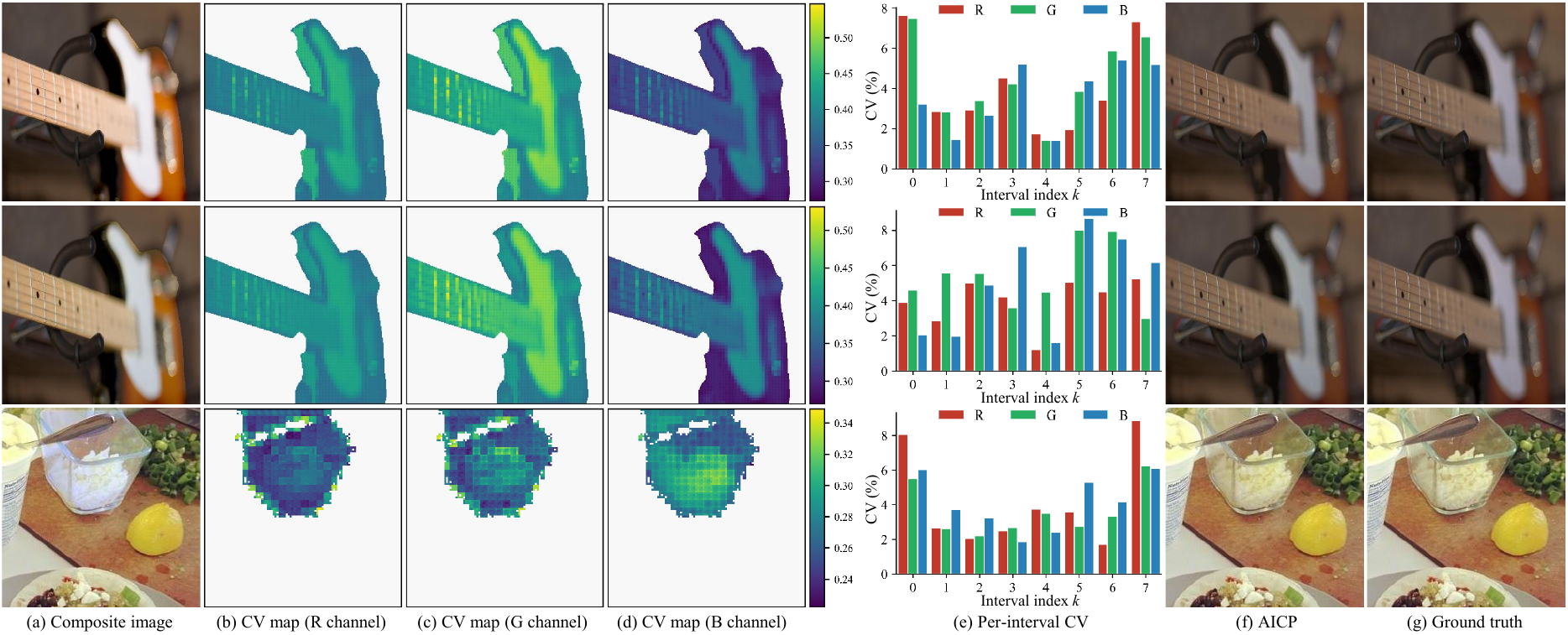}
\caption{
Visualization of the learned intervals and harmonization results on three test samples from the iHarmony4 dataset~\cite{cong2020dovenet}.
The first two samples share the same foreground object and background but differ in foreground illumination, while the third sample contains a different scene.
From left to right: (a) composite image, (b)--(d) spatial coefficient of variation (CV) maps of the learned intervals on the R, G, and B channels, (e) per-interval CV bar plots for the R, G, and B channels, (f) harmonized result of AICP, and (g) ground truth.
Each row uses its own color scale to better reveal the spatial patterns within the foreground, as the absolute CV values differ across samples.
Note that the third sample is cropped around the foreground for better visualization.
}
\label{fig-interval-results}
\end{figure*}

\subsection{Visualization and Analysis}

Fig.~\ref{fig-interval-results} visualizes the learned intervals on three representative test samples from the iHarmony4 test set~\cite{cong2020dovenet}.
The spatial coefficient of variation (CV) maps in (b)--(d) exhibit clear patterns within the foreground, confirming that the learned intervals vary across spatial locations rather than being uniformly distributed.
A more revealing observation comes from the first two samples, which share the same foreground object and background but differ in foreground illumination.
Despite the identical object, their CV distributions differ noticeably: the first sample exhibits more pronounced spatial variation, whereas the second sample is more uniformly distributed.
This indicates that the learned intervals adapt to the local color distribution rather than being tied to the object identity, since the same object under different illumination leads to different interval allocations.
The per-interval CV bar plots in (e) further quantify this effect.
Taking the R channel as an example, both the first and third samples exhibit a clear U-shaped pattern: the boundary intervals (interval 0 and interval 7) show a CV of 7--9\%, which is noticeably higher than the 1--5\% observed for the middle intervals.
This suggests that for certain color channels, the network allocates more adaptive capacity to the boundary color ranges, where the input color distributions vary more across the foreground.
Finally, the last two columns compare the harmonized results of AICP (f) with the ground truth (g), showing that AICP produces visually coherent results under different lighting conditions.

\begin{table}[!t]
\caption{Comparison of FLOPs, memory cost, and inference time at a $1024 \times 1024$ resolution.}
\label{table-infer-1024}
\centering
\begin{tabular}{c|ccc}
\hline
Method                        & FLOPs (G)↓ & Mem. (MB)↓ & Time (ms)↓ \\
\hline
Harmonizer~\cite{ke2022harmonizer} & 0.035 & 1413 & 16.98 \\
DCCF~\cite{xue2022dccf}            & 12.68 & 1569 & 50.44 \\
PCT-Net~\cite{guerreiro2023pct}    & 13.04 & 1603 & 29.11 \\
AICT~\cite{meng2024high}           & 14.35 & 1621 & 30.72 \\ 
Cascaded LUT                       & 13.13 & 1745 & 34.96 \\ \hline
Our AICP                           & 13.13 & 1653 & 34.14 \\ \hline
\end{tabular}
\end{table}

\begin{table}[!t]
\caption{Comparison of FLOPs, memory cost, and inference time at a $2048 \times 2048$ resolution.}
\label{table-infer-2048}
\centering
\begin{tabular}{c|ccc}
\hline
Method                        & FLOPs (G)↓ & Mem. (MB)↓ & Time (ms)↓ \\
\hline
Harmonizer~\cite{ke2022harmonizer} & 0.035 & 2333 & 33.17 \\
DCCF~\cite{xue2022dccf}            & 12.68 & 2925 & 88.92 \\
PCT-Net~\cite{guerreiro2023pct}    & 13.04 & 2399 & 38.66 \\
AICT~\cite{meng2024high}           & 14.35 & 1977 & 42.28 \\ 
Cascaded LUT                       & 13.13 & 2449 & 57.27 \\ \hline
Our AICP                           & 13.13 & 2205 & 50.85 \\ \hline
\end{tabular}
\end{table}

\subsection{Efficiency Analysis}\label{efficiency}

We further compare the FLOPs, memory cost, and inference time of AICP with state-of-the-art methods on the HAdobe5k subset at $1024 \times 1024$ and $2048 \times 2048$ resolutions.
These metrics are crucial for evaluating the computational efficiency and scalability of high-resolution image harmonization methods.
All tests are conducted on a computer equipped with 32GB of memory and an NVIDIA 2080 Ti GPU.
Tables~\ref{table-infer-1024} and~\ref{table-infer-2048} show the comparison results at the two resolutions, respectively. 
Note that the reported FLOPs remain constant across resolutions because they are dominated by the fixed-resolution LR parameter network, while the lightweight pixel-wise LUT lookup and affine operations in the HR branch are executed via custom kernels and contribute negligibly to total FLOPs.
To isolate the benefit of direct interval prediction, we implement a variant that adopts the cascaded LUT architecture of AICT~\cite{meng2024high} to predict the affine coefficients, denoted as ``Cascaded LUT''.

At both resolutions, Harmonizer~\cite{ke2022harmonizer} achieves the lowest FLOPs and inference time, as it performs global RGB-to-RGB adjustments without predicting pixel-wise transformation parameters.
DCCF~\cite{xue2022dccf} has the highest memory cost and inference time at $2048 \times 2048$, since it requires upsampling neural filter maps to the full resolution.
Compared with AICT~\cite{meng2024high}, AICP reduces FLOPs from 14.35G to 13.13G at both resolutions, demonstrating the efficiency of direct interval prediction over the cascaded LUT design.
The memory cost of AICP is slightly higher than that of AICT (2205 MB vs. 1977 MB at $2048 \times 2048$), which can be attributed to the additional storage of per-location knot positions and the intermediate buffers required by the customized CUDA kernel.
The inference time also increases modestly (50.85 ms vs. 42.28 ms at $2048 \times 2048$), which is an acceptable trade-off given the consistent accuracy improvements reported in Section~\ref{comparison} and the reduced parameter count shown in Fig.~\ref{fig-model-size}.

Compared with the cascaded LUT design, AICP achieves the same FLOPs (13.13G) but consistently lower memory cost and inference time at both resolutions.
Although the FLOPs are comparable, the cascaded design requires higher memory cost and longer inference time because it must store and query two LUTs.
Specifically, at $2048 \times 2048$, AICP reduces the memory cost from 2449 MB to 2205 MB and the inference time from 57.27 ms to 50.85 ms.
Combined with the accuracy comparison in Section~\ref{ablation}, where AICP also achieves lower fMSE than the cascaded design, these results confirm that directly predicting intervals is more effective and more efficient than approximating non-uniform sampling with cascaded LUTs.

Compared with PCT-Net~\cite{guerreiro2023pct}, AICP achieves comparable FLOPs (13.13G vs. 13.04G) and lower memory cost at $2048 \times 2048$ (2205 MB vs. 2399 MB).
The reduced memory cost stems from the fact that the parameter maps in AICP have a fixed size, whereas PCT-Net must align the upsampled parameter maps with the composite images, leading to higher memory consumption.
Although the inference time of AICP is longer than that of PCT-Net, the gap remains small relative to the accuracy gain, and the overall framework stays practical for high-resolution images.

\section{Conclusion}

In this paper, we proposed AICP, an Adaptive-Interval Color Parameterization framework for high-resolution image harmonization.
Unlike AICT, which directly regresses RGB color values, AICP predicts per-pixel affine coefficients in a continuous parameter space, reducing interpolation artifacts while capturing cross-channel interactions and local color non-linearities. 
Furthermore, AICP learns position-dependent sampling intervals adapted to local color distributions, eliminating the cascaded LUTs required in AICT, and employs a custom CUDA kernel to perform lookup and interpolation efficiently during end-to-end training and full-resolution inference.
Extensive experiments across multiple benchmarks demonstrate that AICP achieves state-of-the-art overall performance with a favorable accuracy--efficiency trade-off, while a user study on real-world composites confirms its perceptual advantages under complex illumination conditions.
Parameterizing pixel-wise color transformations with spatially adaptive intervals offers a compact and effective paradigm for high-resolution image harmonization and related dense color-editing tasks.



\bibliography{refer}
\bibliographystyle{IEEEtran}


\vfill

\end{document}